\documentclass[letterpaper]{article} 
\usepackage[ccby]{aaai2027}  
\usepackage[hyphens]{url}  
\usepackage{graphicx} 
\usepackage{natbib}  
\usepackage{caption} 
\usepackage{amsmath}
\usepackage{amssymb}
\usepackage{algorithm}
\usepackage{algorithmic}

\usepackage{newfloat}
\usepackage{listings}
\DeclareCaptionStyle{ruled}{labelfont=normalfont,labelsep=colon,strut=off} 
\floatstyle{ruled}
\newfloat{listing}{tb}{lst}{}
\floatname{listing}{Listing}

\usepackage{booktabs}
\usepackage{multirow}
\usepackage{colortbl}
\usepackage{subcaption}
\newcommand{\legendmarker}[2]{\ensuremath{\mathord{\vcenter{\hbox{\resizebox{!}{1.05ex}{{\color[RGB]{#1}$#2$}}}}}}}
\title{SGNet: A Scan-then-Gaze Network for Efficient Moving Object Detection in Satellite Videos}
\author{
    Hongge Li\textsuperscript{\rm 1},
    Qiang Ling\textsuperscript{\rm 1}\corresponding,
    Yihang Luo\textsuperscript{\rm 1},
    Chao Xiao\textsuperscript{\rm 1},\\
    Qian Yin\textsuperscript{\rm 1},
    Miao Li\textsuperscript{\rm 1},
    Jungang Yang\textsuperscript{\rm 1},
    Nuo Chen\textsuperscript{\rm 2}\corresponding
}
\affiliations{
    \textsuperscript{\rm 1}College of Electronic Science and Technology, National University of Defense Technology, China \\
    \textsuperscript{\rm 2}School of AI for Science, Peking University, China\\
    lhg@nudt.edu.cn, lingqiang16@nudt.edu.cn, chennuo@pku.edu.cn
}

\begin{document}

\maketitle

\begin{abstract}
Moving object detection (MOD) in satellite videos is a challenging task due to small target sizes, large-scale scenes, and complex background clutter. Motion cues in videos can often provide more distinct features for MOD. However, existing methods typically process the entire video densely, overlooking the spatial sparsity of moving targets in satellite videos, which wastes substantial computational resources on extensive backgrounds.
To address this issue, we propose a scan-then-gaze network (SGNet), which is inspired by the human visual system (HVS) to achieve efficient dense-to-sparse spatio-temporal modeling.
Specifically, in step 1, mimicking the peripheral vision of retinal rod cells, SGNet performs a coarse "scanning" to rapidly localize potential target regions. This step transforms dense features into sparse features, thereby discarding vast background regions. In step 2, mimicking the foveal vision of retinal cone cells, SGNet performs fine-grained "gazing" over the sparse features to refine the features efficiently. In this step, we design a trajectory aggregation attention (TAA) module that aggregates features along short-term trajectories from adjacent frames, thereby improving the separability between targets and background clutter, as well as among different targets.
Extensive experiments on the VISO and SDM-Car datasets demonstrate the superiority of the proposed SGNet in both detection accuracy and inference efficiency compared to existing methods.
\end{abstract}

\begin{links}
  \link{Code}{https://github.com/xiao6pinggai/SGNet_AAAI}
\end{links}

\begin{figure}
  \centering
  \includegraphics[width=\linewidth]{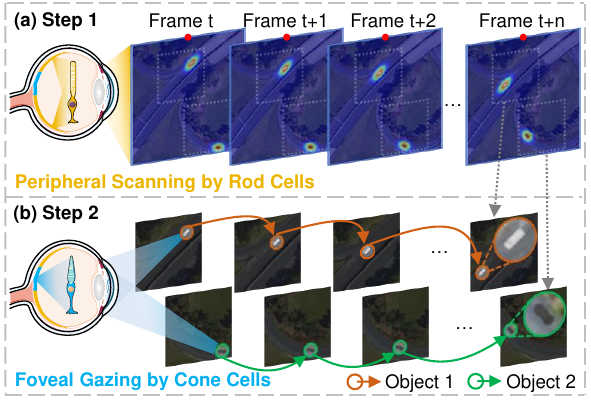} 
  \caption{Biomimetic "peripheral-foveal" mechanism for MOD.
  (a) The process of peripheral scanning by rod cells generates coarse potential target regions for each frame. (b) The process of foveal gazing by cone cells exclusively focuses on the potential regions to finely predict the precise object positions while ignoring redundant background regions.}
  \label{fig:hvs}
\end{figure}

\section{Introduction}
As a fundamental task in intelligent remote sensing interpretation, moving object detection (MOD) in satellite videos is widely applied in urban traffic monitoring~\cite{ao2019needles, ahmadi2019moving} and military reconnaissance~\cite{wang2024mctracker,guo2022first}. 
The task aims to continuously localize moving targets from satellite videos with a large field of view (FoV).

However, achieving accurate and efficient MOD in satellite videos remains highly challenging due to the long imaging distance and atmospheric degradation: \textbf{(1) Small targets in complex backgrounds}: the low signal-to-clutter ratio (SCR) of targets makes their spatial features highly susceptible to interference from background clutter; \textbf{(2) Moving targets in large-scale scenes}: satellite videos are acquired continuously over large-scale scenes with high resolution, while a moving target usually occupies less than 0.01\% of the whole image~\cite{li2023direction, xia2018dota}, resulting in substantial computational redundancy over large background regions.

Some methods~\cite{hu2025dome, shi2025hs, zheng2025prnet} focus on spatial modeling to capture the local saliency of targets. However, strong background clutter in satellite videos often prevents accurate target localization. Other methods~\cite{xiao2021dsfnet, chen2024micpl, fang2026spatio, duan2024triple, tong2024st} focus on spatio-temporal modeling to capture target motion cues, achieving better detection performance.

Although these methods have improved the spatio-temporal representation of targets, they still suffer from three limitations due to overlooking target sparsity and struggling with complex backgrounds: \textbf{\textit{(1) High computational redundancy}}: dense video processing in scenes with sparse targets causes substantial computational redundancy; \textbf{\textit{(2) High false alarms}}: models tend to respond excessively to clutter and noise when learning target characteristics; 
\textbf{\textit{(3) Low recall}}: the severe interference from background clutter limits the effective utilization of temporal continuity of small targets.

\begin{figure}
  \centering
  \includegraphics[width=1\linewidth]{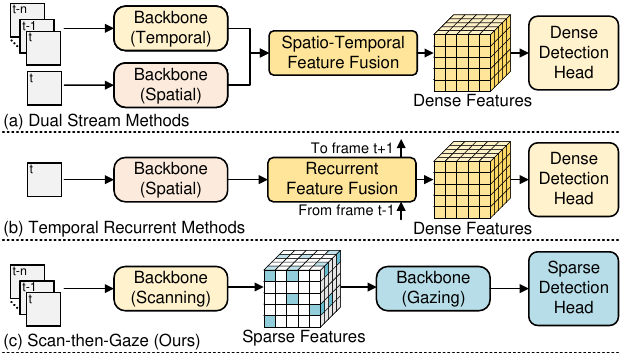}
  \caption{Comparison of spatio-temporal object detection methods. Both (a) dual-stream methods and (b) temporal recurrent methods process and maintain dense feature representations throughout their pipelines. (c) Our method introduces a scanning backbone to generate sparse features, and a gazing backbone to further capture the spatio-temporal cues.}

  \label{fig:different_framework}
\end{figure}

In the HVS, moving targets are localized through two complementary steps: scanning and gazing.
As illustrated in Fig.~\ref{fig:hvs}(a), peripheral rod cells are sensitive to luminance changes, enabling coarse screening of potential target regions over a large FoV rapidly. 
In contrast, foveal cone cells possess high-resolution perceptual capability, performing fine-grained discrimination between real moving targets and false candidates via short-term observation, as shown in Fig.~\ref{fig:hvs}(b), thereby enabling accurate target localization~\cite{rucci2015unsteady}. 
Inspired by this mechanism~\cite{ghosh2023automatic}, we propose a dense-to-sparse framework for MOD in satellite videos, termed the scan-then-gaze network (SGNet). 

As shown in Fig.~\ref{fig:different_framework}(a) and (b), existing methods~\cite{xiao2021dsfnet, ying2025infrared} of MOD for spatio-temporal feature extraction typically either adopt dual-stream architectures to model spatial and temporal features in parallel or exploit temporal recurrence to propagate cross-frame information. Nevertheless, both still rely on dense feature computation over all frames.
Different from these methods, Fig.~\ref{fig:different_framework}(c) illustrates the proposed scan-then-gaze pipeline. Specifically, SGNet first mimics the scanning function of rod cells to perform lightweight feature extraction on the input frames. It jointly exploits motion and appearance to rapidly localize coarse potential target regions. Here, dense video features are transformed into sparse spatio-temporal point features, where most background regions are removed while moving targets are preserved as spatio-temporal tubes. Subsequently, SGNet mimics the function of cone cells to perform fine-grained extraction of local spatio-temporal contextual features from the sparse features.
"Scanning" and "gazing" are implemented in SGNet by the scanning-rod-cell (SRC) module and the gazing-cone-cell (GCC) module, respectively.

Fine-grained feature extraction inherently relies on accurate motion perception. Therefore, we design a trajectory aggregation attention (TAA) module within the GCC module to model the diverse motion patterns of different targets and further exploit motion cues embedded in sparse features.
Specifically, TAA projects the semantic representation of each point into a motion query, and encodes the displacement geometry of candidate points in adjacent frames into motion embeddings as keys. It then employs an attention mechanism to aggregate features along the short-term trajectory triplets, thereby improving the feature representation of each point. The main contributions are summarized as follows:
\begin{itemize}
\item  We propose a dense-to-sparse framework for efficient MOD in satellite videos, named SGNet. By mimicking the cooperative processing mechanism of rod cells and cone cells, SGNet first transforms dense features into sparse features, and then performs fine-grained spatio-temporal context modeling, thereby reducing computational redundancy in background regions.
\item We design a TAA module to model the motion cues of the targets. TAA conducts fine-grained feature aggregation along short-term trajectories, which can improve the separability between targets and background clutter, as well as among different targets in the temporal domain.
\item Extensive experiments on the VISO~\cite{yin2021detecting} and SDM-Car~\cite{zhang2024sdm} satellite video vehicle detection datasets demonstrate the superiority of SGNet in both detection accuracy and inference efficiency compared to existing methods.
\end{itemize}

\section{Related work}
\subsection{Moving object detection}
Recent methods for detecting targets in remote sensing fields can be broadly categorized into spatial-based and spatio-temporal-based methods.
Spatial-based methods~\cite{zheng2025prnet,li2022dense,shi2025hs,cai2024poly} mainly model target appearance, which is often unreliable in low-SCR scenes. This limitation has motivated increasing efforts to exploit temporal information for MOD. Spatio-temporal methods can be broadly divided into two categories: dual stream feature fusion and temporal recurrent modeling.

Dual-stream methods~\cite{lalonde2018clusternet,xiao2021dsfnet,chen2024micpl,liu2026mi,fang2026spatio,yan2023stdmanet,duan2024triple} extract spatial and temporal features in parallel and fuse them to enhance current-frame representations. They exploit 3D convolutions, temporal differencing, cross-frame attention, or frequency-domain features to capture the motion cues of reference frames. Compared with spatial-based methods, these approaches improve detection performance but incur repeated computation.
Temporal recurrent methods~\cite{ying2025infrared,chen2024sstnet,tong2024st} propagate and fuse information across frames through recurrent modeling. They capture longer-range temporal cues but compress historical information into a fixed-size memory, which may cause feature degradation over time. Moreover, they still rely on spatial-based feature extraction methods for each frame.
In addition, some methods introduce explicit motion or background priors into the network design to improve robustness~\cite{li2023direction,zhang2025mocid,feng2023sdanet,yin2026dmodnet,zhang2025diffmod}.

These methods provide effective spatio-temporal modeling from different perspectives and demonstrate the value of temporal information for MOD. However, most of them still perform dense video processing over the full FoV, resulting in substantial computational redundancy.

\subsection{Efficient object detection}
Existing efficient object detection methods mainly reduce computational cost from two perspectives. On the one hand, they employ lightweight backbones~\cite{sapkota2025yolo26,li2025remdet} and efficient operators~\cite{chollet2017xception} to reduce the feature extraction cost at each spatial location. On the other hand, they concentrate computationally expensive operations on informative regions~\cite{yang2019clustered,hu2025dome,liu2024esod,yang2022querydet,pan2025real,du2023adaptive}. Overall, the computational cost of a detector is jointly determined by the computational cost per spatial location and the number of effective locations being processed.

However, these methods either retain dense feature extraction in their core pipelines or achieve only coarse-grained patch-level sparsification.
This limitation becomes more pronounced in MOD in satellite videos, where multiple input frames are required to extract motion cues and more than 99.9\% of pixels belong to the background. To address this issue, our method represents dense video as sparse spatio-temporal points and achieves pixel-level sparsification to make the spatio-temporal modeling more efficient.
\begin{figure*}[!t]
  \centering  
  \includegraphics[width=1\linewidth]{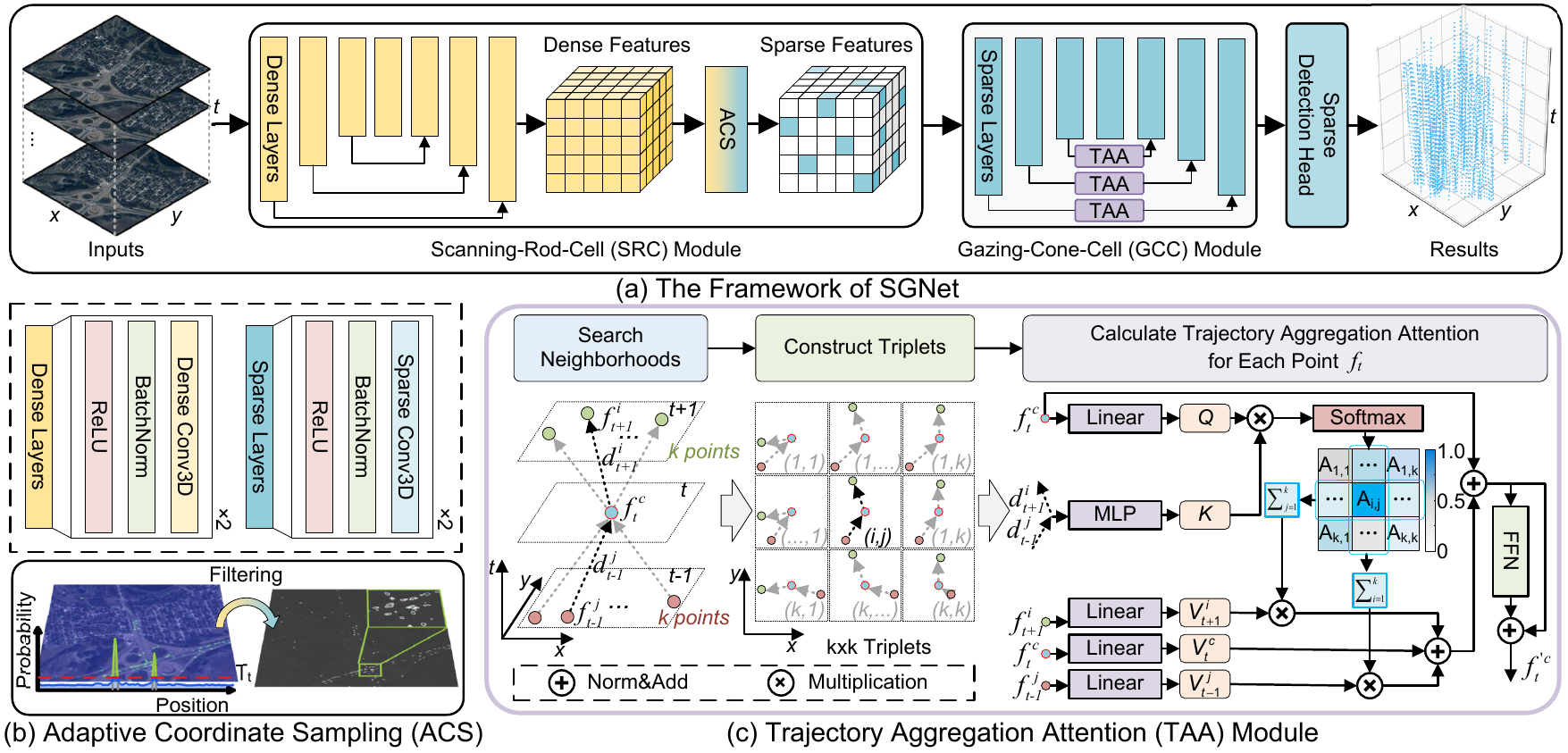}
  \caption{(a) Architecture of our method. The scanning-rod-cell (SRC) module processes $T$ consecutive frames into coarse sparse features, which are subsequently fed into gazing-cone-cell (GCC) module for fine-grained feature extraction. (b) Adaptive coordinate sampling (ACS). This operation utilizes an adaptive threshold ($T_t$) to filter out background regions, thereby achieving the transformation from dense features into sparse features. (c) Trajectory Aggregation Attention (TAA) Module. It selects top-K candidate points within adjacent frames to construct \(K \times K\) trajectory triplets. Trajectory attention scores are computed for all sparse points to aggregate features along the trajectories.}

  \label{fig:my_visio_diagram}
\end{figure*}
\section{Method}

\subsection{Overview}
The architecture of SGNet is shown in Fig.~\ref{fig:my_visio_diagram}. 
Inspired by the complementary roles of rod cells and cone cells in the HVS, SGNet follows a cascaded coarse-to-fine design with two core modules, scanning-rod-cell (SRC) module and gazing-cone-cell (GCC) module. 
Given $T$ consecutive input frames, the SRC module first transforms dense features into sparse features.
Then, the sparse features are processed by the GCC module for fine-grained spatio-temporal feature extraction and feature enhancement. 
Finally, the sparse detection head outputs the bounding box predictions for all input frames.

\subsection{Scanning-Rod-Cell Module}
\label{sec:rod_cell}
The SRC module is designed to rapidly predict the target distribution and sparsify the dense inputs.
As illustrated in Fig.~\ref{fig:my_visio_diagram}(a), the SRC module is implemented as a lightweight 3D U-Net~\cite{ronneberger2015u} integrated with an adaptive coordinate sampling (ACS) operation. Given an input of $T$ consecutive frames, the SRC module first predicts $T$ target probability maps through convolutional operations. Subsequently, as detailed in Fig.~\ref{fig:my_visio_diagram}(b), the ACS transforms these dense features into sparse features through adaptive thresholding. Specifically, $T_t$ is formulated as
\begin{align}
  T_t &= \mu_t + \beta \cdot \sigma_t,
  \label{eq:threshold}
\end{align}
where $T_t$, $\mu_t$, and $\sigma_t$ denote the threshold, mean, and standard deviation of the target probability feature map at frame $t$, respectively. The strength coefficient $\beta$ controls the sparsity level of the sampled features. Briefly, a larger $\beta$ increases feature sparsity by filtering out more background regions, while a smaller $\beta$ preserves more candidate regions with lower sparsity.

The ACS substantially reduces redundant computation and allows subsequent steps to focus exclusively on target-relevant regions, thereby making pixel-level sparsification. 

To ensure high target recall in the SRC module, we introduce elliptical Gaussian heatmaps to supervise the prediction of the target probability distribution. Since SRC is designed to rapidly screen potential target regions, we tolerate some merged target responses and false alarms. Following the 3-$\sigma$ rule, each Gaussian heatmap is scaled to cover the corresponding ground-truth box, thereby preserving the target completeness.

\begin{table*}
  \centering
  \setlength{\tabcolsep}{5pt}
  \begin{tabular}{lcccccccccc}
    \toprule
    \multirow{2}{*}{\centering Method}
    & \multirow{2}{*}{\centering Publications}
    & \multicolumn{4}{c}{VISO}
    & \multicolumn{4}{c}{SDM-Car}
    & \multirow{2}{*}{\centering Params.(M)} \\
    \cmidrule(lr){3-6}
    \cmidrule(lr){7-10}
    & & Re(\%)$\uparrow$ & Pr(\%)$\uparrow$ & F1(\%)$\uparrow$ & FPS$\uparrow$
      & Re(\%)$\uparrow$ & Pr(\%)$\uparrow$ & F1(\%)$\uparrow$ & FPS$\uparrow$
      & \\
    \midrule

    CenterNet
    & ICCV 2019
    & 70.14 & 78.63 & 73.81 & 58.82
    & 53.37 & 53.05 & 50.64 & 31.25
    & 19.44 \\

    CEASC
    & CVPR 2023
    & 48.22 & 66.59 & 55.46 & 50.44
    & 40.74 & 52.65 & 44.56 & 31.60
    & 43.18 \\

    RT-DETR
    & CVPR 2024
    & 34.02 & 59.28 & 42.48 & 14.48
    & 38.29 & 46.63 & 40.85 & 13.84
    & 32.81 \\

    PRNet
    & arXiv 2025
    & 31.11 & 62.34 & 41.05 & 53.56
    & 30.34 & 33.42 & 26.93 & 26.56
    & 7.77 \\

    YOLO26
    & arXiv 2025
    & 37.28 & 65.21 & 47.15 & \underline{64.80}
    & 38.97 & 55.07 & 44.43 & \underline{40.80}
    & 21.77 \\

    \midrule

    DSFNet
    & GRSL 2021
    & 83.10 & 88.04 & 85.35 & 9.27
    & 67.14 & 71.95 & 68.09 & 4.57
    & \underline{6.58} \\

    Tridos
    & TGRS 2024
    & 73.12 & 83.72 & 77.95 & 3.02
    & 50.54 & 69.75 & 57.20 & 1.32
    & 14.13 \\

    MICPL
    & TNNLS 2024
    & 78.91 & \underline{91.13} & 84.15 & 9.28
    & 60.72 & \underline{77.31} & 66.97 & 4.59
    & 17.74 \\

    DiffMOD*
    & arXiv 2025
    & 87.00 & 83.00 & 85.00 & --
    & -- & -- & -- & --
    & -- \\

    LSCNet*
    & TGRS 2025
    & \underline{88.40} & 85.00 & \underline{86.50} & --
    & -- & -- & -- & --
    & 6.63 \\

    TDCNet
    & AAAI 2026
    & 68.11 & 85.60 & 75.53 & 3.63
    & \underline{67.69} & 75.59 & \underline{70.28} & 1.69
    & 24.90 \\

    \rowcolor[RGB]{230,250,230}
    \textbf{SGNet (Ours)}
    & --
    & \textbf{89.09}
    & \textbf{91.80}
    & \textbf{90.41}
    & \textbf{132.59}
    & \textbf{68.40}
    & \textbf{78.47}
    & \textbf{72.29}
    & \textbf{62.81}
    & \textbf{1.73} \\

    \bottomrule
    \multicolumn{11}{l}{
      \footnotesize
      The best results are \textbf{bold}, the second-best results are
      \underline{underlined}, and * indicates results reported in the original papers.
    } \\
  \end{tabular}
  \caption{Quantitative comparison with spatial-based and spatio-temporal-based methods on the VISO and SDM-Car datasets.}
  \label{tab:sota_comparison}
\end{table*}
\subsection{Gazing-Cone-Cell Module}
\label{sec:cone_cell}
The GCC module is designed to model fine-grained spatio-temporal motion cues of targets, improving the ability of the model to separate true targets from merged target responses and false alarms. It consists of a higher-capacity sparse 3D U-Net and a trajectory aggregation attention (TAA) module.

The U-Net with sparse 3D convolutions can efficiently refine multi-scale spatio-temporal features on candidate regions. 
However, convolution kernels with fixed receptive fields also have limitations in modeling the fine-grained temporal dependencies of moving targets.
Therefore, we further design the TAA module to aggregate features along candidate trajectories to improve the separability between targets and background clutter, as well as among different targets.

Let $\mathbf{f}_t^c \in \mathbb{R}^{C}$ denote the feature of the current point in frame $t$, and let $\mathbf{c}_t^c=(x_t^c,y_t^c)$ denote its spatial coordinate. As shown in Fig.~\ref{fig:my_visio_diagram}(c), TAA searches for neighbors inside a large window in frames $t-1$ and $t+1$ for each current point. It retains the $K$ candidate points with the minimum L2 norm of feature difference, which avoids global candidate matching and limits the introduction of irrelevant background features. We denote the selected candidate sets as $\mathcal{N}_{t-1}^{c}$ and $\mathcal{N}_{t+1}^{c}$, and index the candidates in frames $t+1$ and $t-1$ by $i$ and $j$, respectively.
The candidates from the two adjacent frames are paired to construct $K \times K$ trajectory triplets:
\begin{equation}
    \mathcal{T}_t^c =
    \left\{
    \left(
    \mathbf{f}_{t-1}^{j},
    \mathbf{f}_{t}^{c},
    \mathbf{f}_{t+1}^{i}
    \right)
    \mid
    j \in \mathcal{N}_{t-1}^{c},
    i \in \mathcal{N}_{t+1}^{c}
    \right\}.
    \label{eq:trajectory_triplets}
\end{equation}

The displacement geometry of each candidate trajectory is represented by
\begin{equation}
    \mathbf{g}_{i,j}^{c}
    =
    \left[
    \mathbf{d}_{t+1}^{c,i},
    \mathbf{d}_{t-1}^{c,j},
    \Delta \mathbf{d}_{i,j}^{c}
    \right],
    \label{eq:trajectory_geometry}
\end{equation}
where $\mathbf{d}_{t+1}^{c,i}
=
\mathbf{c}_{t+1}^{i}
-
\mathbf{c}_{t}^{c}$ and
$\mathbf{d}_{t-1}^{c,j}
=
\mathbf{c}_{t}^{c}
-
\mathbf{c}_{t-1}^{j}$
denote the two consecutive displacements, and
$\Delta \mathbf{d}_{i,j}^{c}
=
\mathbf{d}_{t+1}^{c,i}
-
\mathbf{d}_{t-1}^{c,j}$
denotes their change.
This representation describes the local displacement pattern of each candidate triplet.

The current feature contains spatio-temporal semantics extracted by sparse 3D convolutions. We project this feature into a latent motion query:
\begin{equation}
    \mathbf{q}_{t}^{c}
    =
    \mathbf{W}_{q}\mathbf{f}_{t}^{c}.
    \label{eq:taa_query}
\end{equation}
Meanwhile, the geometry of each candidate triplet is encoded to obtain its motion embedding representation:
\begin{equation}
    \mathbf{k}_{i,j}^{c}
    =
    \operatorname{MLP}
    \left(
    \mathbf{g}_{i,j}^{c}
    \right),
    \label{eq:taa_key}
\end{equation}
where $\operatorname{MLP}(\cdot)$ denotes a multilayer perceptron. Here, we employ an attention mechanism to score the candidate short-term trajectory.

The trajectory attention weight is calculated as
\begin{equation}
    A_{i,j}^{c}
    =
    \operatorname{softmax}
    \left(
    (\mathbf{q}_{t}^{c})^{\mathsf{T}}
    \mathbf{k}_{i,j}^{c}
    \right),
    \label{eq:trajectory_attention}
\end{equation}
where the normalization is performed over all valid candidate triplets for the current point.

Aggregating the $K \times K$ candidate triplets is equivalent to aggregating the $2 \times K$ candidate points with their respective marginalized weights:
\begin{equation}
    w_{+,i}^{c}
    =
    \sum_{j=1}^{K}
    A_{i,j}^{c},
    \qquad
    w_{-,j}^{c}
    =
    \sum_{i=1}^{K}
    A_{i,j}^{c}.
    \label{eq:marginal_attention}
\end{equation}
The value features are first obtained by linear projection:
\begin{equation}
    \mathbf{v}_{t}^{c}
    =
    \mathbf{W}_{v}^{0}\mathbf{f}_{t}^{c},
    \quad
    \mathbf{v}_{t-1}^{j}
    =
    \mathbf{W}_{v}^{-}
    \mathbf{f}_{t-1}^{j},
    \quad
    \mathbf{v}_{t+1}^{i}
    =
    \mathbf{W}_{v}^{+}
    \mathbf{f}_{t+1}^{i}.
    \label{eq:value_projection}
\end{equation}
The trajectory message is then obtained by weighted aggregation and output projection:
\begin{equation}
    \mathbf{m}_{t}^{c}
    =
    \mathbf{W}_{o}
    \left\{
    \mathbf{v}_{t}^{c}
    +
    \sum_{j=1}^{K}
    w_{-,j}^{c}
    \mathbf{v}_{t-1}^{j}
    +
    \sum_{i=1}^{K}
    w_{+,i}^{c}
    \mathbf{v}_{t+1}^{i}
    \right\}.
    \label{eq:trajectory_message}
\end{equation}
We then update the aggregated feature using a residual connection and an FFN.
\begin{equation}
    \widetilde{\mathbf{f}}_{t}^{c}
    =
    \mathbf{f}_{t}^{c}
    +
    \mathbf{m}_{t}^{c}.
    \label{eq:taa_residual}
\end{equation}
\begin{equation}
    \mathbf{f}_{t}^{\prime c}
    =
    \widetilde{\mathbf{f}}_{t}^{c}
    +
    \operatorname{FFN}
    \left(
    \widetilde{\mathbf{f}}_{t}^{c}
    \right).
    \label{eq:taa_output}
\end{equation}

For points without valid candidates in both adjacent frames, TAA bypasses trajectory aggregation and preserves their original features through the residual path. By performing fine-grained aggregation over trajectory triplets for each point, TAA improves the separability between targets and background clutter, as well as among different targets.

Finally, the GCC module feeds the refined features into a sparse detection head. Building upon the detection head proposed in CenterNet~\cite{duan2019centernet}, we replace its original dense convolutions with sparse convolutions to accommodate the sparse features.

\section{Experiments}
\label{sec:experiments}
\subsection{Datasets and Evaluation Metrics}
We evaluate SGNet on the VISO dataset~\cite{yin2021detecting} and the SDM-Car dataset~\cite{zhang2024sdm}. Here, VISO (Jilin-1, 0.92 m, 10 FPS) contains 70 training videos at $512 \times 512$ pixels and 7 test videos at $1024 \times 1024$ pixels, averaging 69.17 targets per frame. SDM-Car (Luojia-3, 0.75 m, 6–8 FPS) contains 64 training videos and 20 test videos at $1920 \times 1080$ pixels, averaging 86.44 targets per frame. Both datasets provide vehicle bounding boxes, most under $8 \times 8$ pixels.

Following existing methods~\cite{xiao2021dsfnet, zhang2024sdm, feng2023sdanet, chen2024micpl} on the VISO and SDM-Car datasets, we compute Recall (Re), Precision (Pr), and F1-score (F1) for each video and report their average values, and determine True Positive (TP), False Positive (FP), and False Negative (FN) using a distance-based criterion with a 5-pixel threshold. In addition, we also report the mean inference speed in FPS to quantitatively evaluate computational efficiency.

\subsection{Implementation Details}
SGNet takes 10 consecutive frames as input and simultaneously outputs detection results for all frames. For neighborhood search in the three skip connections of TAA, we use spatial window sizes of $15\times15$, $11\times11$, and $7\times7$, respectively, to provide sufficient coverage for the inter-frame displacement of moving targets at the corresponding feature scales. The model is trained for 45 epochs using the Adam optimizer with a batch size of 8. The initial learning rate is set to $2 \times 10^{-3}$ and decayed by a factor of 10 at the 10th, 25th, and 35th epochs. The random seed is set to 317. All models are implemented in \textit{PyTorch} and sparse operations are supported by the \textit{SpConv library}. The training and evaluation experiments are conducted on a single NVIDIA RTX 4090 GPU. For fair comparison, inference is performed with a batch size of 1 in full precision.

We supervise the training process using a composite loss function. For the detection head, we adopt the loss function $L_{\mathrm{det}}$ used in CenterNet~\cite{duan2019centernet}. For the SRC module, we utilize the elliptical Gaussian heatmap described in Sec.~\ref{sec:rod_cell} and penalty-reduced focal loss~\cite{law2018cornernet} for supervision. The loss is denoted as $L_{\mathrm{src}}$.

The total loss function $L$ is computed as:
\begin{equation}
L = \frac{1}{T} \left( L_{\mathrm{src}} + L_{\mathrm{det}} \right),
\end{equation}
where $T$ denotes the number of input frames, and both $L_{\mathrm{src}}$ and $L_{\mathrm{det}}$ are defined as the sums of the corresponding losses over all $T$ frames.

Since gradients of $L_{\mathrm{det}}$ can propagate through the retained feature points and discarded background can be supervised by $L_{\mathrm{src}}$, the entire dense-to-sparse network can be trained end to end.

\begin{figure}[!t]
  \centering  
  \includegraphics[width=1\linewidth]{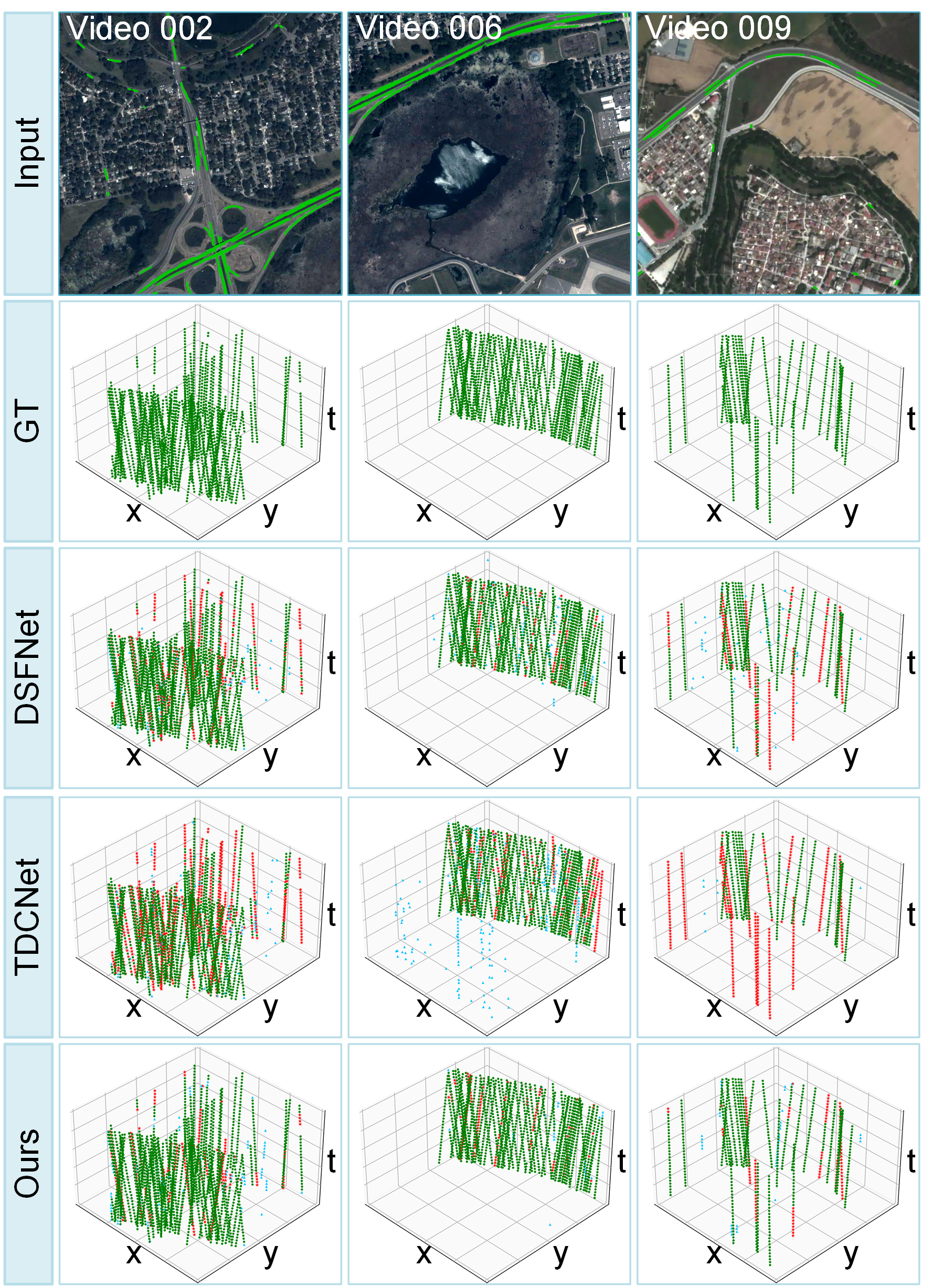}
  \caption{Qualitative comparison between our proposed method and other methods on the VISO dataset. The green lines represent ground-truth trajectories, while green \legendmarker{0,128,0}{\bullet}, red \legendmarker{255,11,11}{\bigstar}, and blue \legendmarker{37,197,254}{\blacktriangle} denote TP, FN, and FP, respectively.}

  \label{fig:points_rscar}
\end{figure}

\begin{figure}[!t]
  \centering  
  \includegraphics[width=1\linewidth]{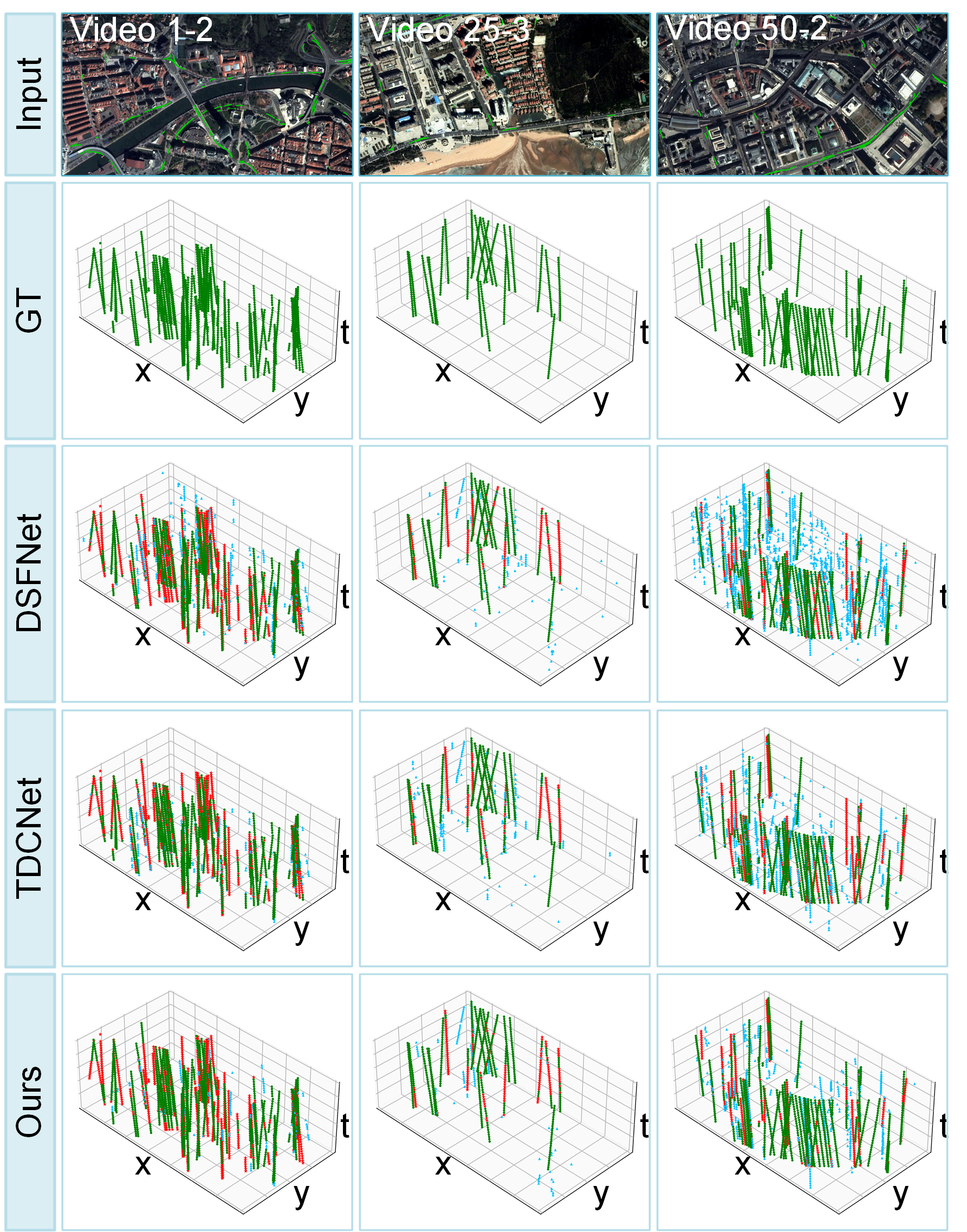}
  \caption{Qualitative comparison between our proposed method and other methods under different scenes on the SDM-Car dataset. The green lines represent ground-truth trajectories, while green \legendmarker{0,128,0}{\bullet}, red \legendmarker{255,11,11}{\bigstar}, and blue \legendmarker{37,197,254}{\blacktriangle} denote TP, FN, and FP, respectively.}

  \label{fig:points_sdmcar}
\end{figure}

\subsection{Comparison with State-of-the-Art Methods}
We compare our proposed method with several state-of-the-art and efficient methods, including spatial-based object detection methods (CenterNet~\cite{duan2019centernet}, CEASC~\cite{du2023adaptive}, RT-DETR~\cite{zhao2024detrs}, PRNet~\cite{zheng2025prnet}, YOLO26~\cite{sapkota2025yolo26}) and spatio-temporal-based object detection methods (DSFNet~\cite{xiao2021dsfnet}, Tridos~\cite{duan2024triple}, MICPL~\cite{chen2024micpl}, DiffMOD~\cite{zhang2025diffmod}, LSCNet~\cite{pan2025real}, TDCNet~\cite{fang2026spatio}). 

\textbf{Quantitative Results. } 
As shown in Tab.~\ref{tab:sota_comparison}, the proposed method achieves superior accuracy and efficiency on both VISO and SDM-Car. 
Specifically, compared with the second-best method, SGNet achieves an F1 improvement of 3.91 percentage points on the VISO dataset and 2.01 percentage points on the SDM-Car dataset. Meanwhile, it supports inference on $1024 \times 1024$ and  $1920 \times 1080$ resolution videos at an FPS of 132.59 and 62.81, respectively.
Moreover, SGNet requires only 1.73M parameters.
We attribute these gains to two main factors. First, the dense-to-sparse design avoids redundant computation over large background regions. Second, TAA aggregates target features along short-term trajectories, improving the separability between real targets and background clutter, as well as among different targets.

\begin{figure}[!t]
  \centering
  \includegraphics[width=1\linewidth]{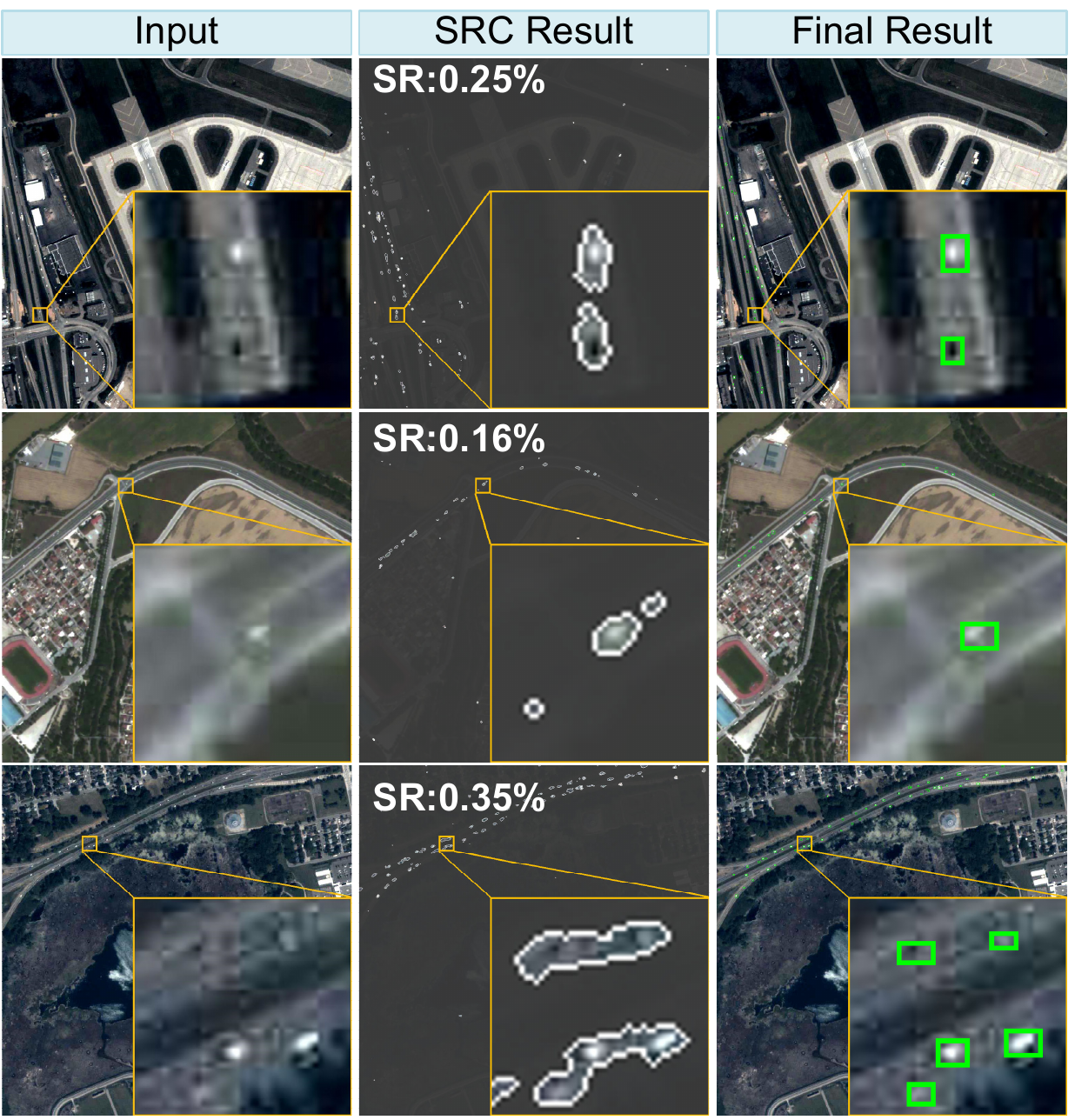}
  \caption{Visualization of the outputs at different stages of our method. The SRC results illustrate the coarse sparse feature outputs of the SRC module. "SR" denotes the ratio of sampled pixels to all image pixels. The final results illustrate the outputs of the SGNet.}
  \label{fig:heatmap_vis}
\end{figure}

\textbf{Qualitative Results.} 
As shown in Fig.~\ref{fig:points_rscar} and Fig.~\ref{fig:points_sdmcar}, SGNet produces more TPs and fewer FNs and FPs in both datasets than competing methods across diverse scenes. 
In addition, Fig.~\ref{fig:heatmap_vis} further shows that SRC filters most background regions with sampling rate (SR) below 1\%. Although the preliminary scanning results of SRC still contain merged target responses and false alarms, GCC with TAA can separate merged targets accurately and suppress false alarms, yielding precise and reliable detection results.

\subsection{Ablation Study}
To comprehensively validate the effectiveness of the core components and parameter configurations in SGNet, we conduct extensive ablation studies on the VISO dataset. 
The studies on the SDM-Car dataset are provided in the supplementary materials.

\subsubsection{\textbf{Contribution of Components.}}
Tab.~\ref{tab:ablation_sgnet} reports the progressive ablation results for SGNet. The baseline (V0) contains SRC without ACS, implemented as a lightweight U-Net, followed by a dense detection head. 
V1 introduces ACS into V0 to convert dense features into sparse representations, increasing the FPS from 26.77 to 155.63 with only a 0.18 decrease in F1. This indicates that ACS reduces most background computation with limited information loss.
\begin{table}[!t]
\centering
\begingroup
\setlength{\tabcolsep}{1.0pt}
\setlength{\aboverulesep}{0.35ex}
\setlength{\belowrulesep}{0.35ex}
\renewcommand{\arraystretch}{1.04}
\small

\begin{tabular}{@{}lcccccc@{}}
\toprule
\multirow{2}{*}{Configuration}
& \multirow{2}{*}{\shortstack[c]{Det.\\Head}}
& \multirow{2}{*}{Re}
& \multirow{2}{*}{Pr}
& \multirow{2}{*}{F1}
& \multirow{2}{*}{FPS}
& \multirow{2}{*}{\shortstack[c]{Params.\\(M)}} \\

& & & & & & \\

\midrule

V0: SRC w/o ACS
& Den.
& 86.60
& 87.08
& 86.62
& 26.77
& \textbf{0.22} \\

V1: V0 $+$ ACS
& Spa.
& 85.92
& 87.31
& 86.44
& \textbf{155.63}
& \textbf{0.22} \\

V2: V0 $+$ GCC w/o TAA
& Den.
& 86.71
& 89.85
& 88.10
& 17.63
& 1.69 \\

V3: V1 $+$ GCC w/o TAA
& Spa.
& 85.97
& 90.73
& 88.23
& 142.66
& 1.69 \\

V4: V3 $+$ CA
& Spa.
& 86.89
& 90.94
& 88.84
& 132.91
& 1.72 \\

V5: V3 $+$ TAA
& Spa.
& \textbf{89.09}
& \textbf{91.80}
& \textbf{90.41}
& 132.59
& 1.73 \\

\bottomrule

\multicolumn{7}{l}{
\footnotesize
Den. and Spa. denote dense and sparse detection heads.
}

\end{tabular}

\endgroup

\caption{Ablation study on framework components.}
\label{tab:ablation_sgnet}

\end{table}

\begin{table}[!t]
\centering
\begingroup
\small
\setlength{\tabcolsep}{1.0pt}

\setlength{\aboverulesep}{0.35ex}
\setlength{\belowrulesep}{0.35ex}
\renewcommand{\arraystretch}{1.00}

\begin{tabular*}{\columnwidth}
{@{}l@{\extracolsep{\fill}}ccccc
@{\extracolsep{0pt}\hspace{5pt}\vrule width \lightrulewidth\hspace{7pt}}c@{\hspace{4pt}}}

\specialrule{\heavyrulewidth}{0pt}{0.45ex}

\multirow{2}{*}{Metric}
& SRC
& \multirow{2}{*}{ACS}
& GCC
& \multirow{2}{*}{TAA}
& \multirow{2}{*}{\shortstack{Det.\\Head}}
& \multirow{2}{*}{\shortstack{Sparse\\Ratio}}

\\

& w/o ACS
&
& w/o TAA
&
&
&
\\

\specialrule{\lightrulewidth}{0pt}{0pt}

Params. (\%)
& 1.97
& 0.00
& 85.41
& 2.03
& 10.59
& 98.03
\\

Runtime (\%)
& 74.17
& 1.39
& 11.89
& 7.05
& 5.50
& 24.44
\\

FLOPs (\%)
& 88.08
& 0.04
& 7.74
& 1.11
& 3.03
& 11.88
\\

\specialrule{\heavyrulewidth}{0pt}{0pt}

\end{tabular*}

\endgroup

\caption{Cost distribution of components.}
\label{tab:component_cost_distribution}

\end{table}
V2 and V3 introduce GCC without TAA into the dense framework of V0 and the sparse framework of V1, respectively. 
Both variants achieve similar and substantial performance improvements, indicating that further feature refinement is beneficial for suppressing false alarm responses. 
The significant difference in inference speed further demonstrates the necessity of sparsification.
V5 further introduces TAA and forms the complete SGNet. Compared with V3, V5 improves recall, precision, and F1 by 3.12, 1.07, and 2.18 percentage points, respectively.
To verify that the performance improvement is not due to the increase in parameters, we replaced TAA with the input-consistent CrossAttention (CA)~\cite{vaswani2017attention} for aggregating features from adjacent frames to obtain V4. However, we found that its improvement remains limited. This demonstrates that fine-grained feature aggregation along candidate trajectories improves feature representations of targets.
Overall, SGNet achieves the best F1 while maintaining 132.59 FPS, validating the effectiveness of the proposed scan-then-gaze design.
\subsubsection{\textbf{Cost distribution of components.}}
As shown in Tab.~\ref{tab:component_cost_distribution}, the components involved in sparse computation contain 98.03\% of the model parameters, while accounting for only 24.44\% of the runtime and 11.88\% of the FLOPs. These results demonstrate that the sparse modeling can greatly reduce computational redundancy and achieve substantially lower inference costs compared to dense modeling.

\subsubsection{\textbf{Effect of the strength coefficient $\beta$ in ACS.}}
ACS adaptively converts dense features into sparse representations, with the strength coefficient $\beta$ controlling the sampling intensity. As shown in Tab.~\ref{tab:ablation_beta}, $\beta$ balances the target hit rate (HR) and false response rate (FR). A target is considered hit if its ground-truth box contains at least one sampled response, while FR is defined as the ratio of activated points outside all ground-truth boxes to the total number of image pixels. $\beta=3$ achieves a favorable trade-off between HR and FR.
Under this setting, SGNet maintains high FPS and low FLOPs while attaining the best F1.

\begin{table}[!t]
  \centering
  \small
  \setlength{\tabcolsep}{1.0pt}
  \setlength{\aboverulesep}{0.35ex}
  \setlength{\belowrulesep}{0.35ex}
  \renewcommand{\arraystretch}{0.98}
    \begin{tabular*}{\columnwidth}{@{\extracolsep{\fill}}ccccccc@{}}
      \toprule
      $\beta$
      & HR(\%)$\uparrow$
      & FR($\times 10^{-4}$)$\downarrow$
      & SR(\%)$\downarrow$
      & F1(\%)$\uparrow$
      & FPS$\uparrow$
      & FLOPs(G)$\downarrow$ \\
      \midrule

      1
      & \textbf{98.75}
      & 75.78
      & 0.98
      & 90.17
      & 119.18
      & 33.64 \\

      \textbf{3}
      & 97.46
      & 14.72
      & 0.31
      & \textbf{90.41}
      & 132.59
      & 25.10 \\

      5
      & 95.95
      & \textbf{7.76}
      & \textbf{0.21}
      & 89.05
      & \textbf{133.58}
      & \textbf{24.27} \\
      \specialrule{\heavyrulewidth}{0.12ex}{0pt}
    \end{tabular*}
  \caption{Effect of the strength coefficient $\beta$ in ACS.}
  \label{tab:ablation_beta}
\end{table}
\begin{table}[!htb]
  \centering
  \small
  \setlength{\tabcolsep}{7pt}
  \setlength{\aboverulesep}{0.35ex}
  \setlength{\belowrulesep}{0.35ex}
  \renewcommand{\arraystretch}{0.98}
  \begin{tabular}{ccccc}
    \toprule
    $K$ & Re(\%)$\uparrow$ & Pr(\%)$\uparrow$ & F1(\%)$\uparrow$ & FPS$\uparrow$ \\
    \midrule
    S
    & 88.40
    & \textbf{92.18}
    & 90.23
    & \textbf{133.49} \\

    \textbf{M}
    & \textbf{89.09}
    & 91.80
    & \textbf{90.41}
    & 132.59 \\

    L
    & 87.92
    & 91.25
    & 89.53
    & 126.27 \\
    \bottomrule
  \end{tabular}
  \caption{Effect of $K$ in TAA.}
  \label{tab:ablation_windows}
\end{table}
\subsubsection{\textbf{Effect of $K$ in TAA.}}
As shown in Tab.~\ref{tab:ablation_windows}, we evaluate different K settings for TAA on the three skip connections of GCC: S \text{[1,1,1]}, M \text{[3,2,1]}, and L \text{[5,4,3]}. All settings outperform the model without TAA, improving F1 by 1.30--2.18 percentage points while retaining over 126 FPS. A small K provides insufficient candidate coverage, whereas a large K introduces irrelevant candidates and additional latency. The medium setting achieves the best trade-off between accuracy and efficiency.

\begin{table}[!htb]
  \centering
  \small
  \setlength{\tabcolsep}{7pt}
  \setlength{\aboverulesep}{0.35ex}
  \setlength{\belowrulesep}{0.35ex}
  \renewcommand{\arraystretch}{0.98}
  \begin{tabular}{cccc}
    \toprule
    $T$
    & Re(\%)$\uparrow$
    & Pr(\%)$\uparrow$
    & F1(\%)$\uparrow$ \\
    \midrule

    1
    & 59.08
    & 69.78
    & 63.30 \\

    5
    & 86.87
    & 91.19
    & 88.90 \\

    \textbf{10}
    & \textbf{89.09}
    & 91.80
    & \textbf{90.41} \\

    20
    & 88.32
    & \textbf{92.40}
    & 90.29 \\
    \bottomrule
  \end{tabular}

  \caption{Effect of the input frame number $T$.}
  \label{tab:ablation_frames_len}
\end{table}

\subsubsection{\textbf{Effect of Number of Input Frames.}}
As shown in Tab.~\ref{tab:ablation_frames_len}, we evaluate input sequences of 1, 5, 10, and 20 frames. While increasing the sequence length provides richer temporal context for better detection performance, it also introduces background variations that slightly reduce the stability and reliability of temporal features. Overall, 10 frames provide the best detection performance.

\section{Conclusion}
In this paper, we propose SGNet for MOD in satellite videos to improve detection accuracy and inference efficiency.
SGNet converts dense features into sparse representations to reduce redundant background computation, while TAA aggregates features along short-term candidate trajectories to improve target representations.
Experiments on the VISO and SDM-Car datasets demonstrate that SGNet achieves superior detection accuracy and inference efficiency compared to existing methods.

\FloatBarrier
\section*{Acknowledgments}
This work was supported by the National Natural Science Foundation of China (Grant No.~62401591) and the General Program of the China Postdoctoral Science Foundation (Grant No.~2026M800138).

\bibliography{sgnet}

\end{document}